\documentclass[11pt]{article}
\usepackage{acl27-posthoc-watermarking}

\begin{document}

\title{TraitMark: A Semantic Post-Hoc Text Watermark}
\title{Leaving a Trait With TraitMark: Semantic Post-Hoc Text Watermarking}

\author[]{\bfseries Janek Bevendorff\kern.1ex}
\author[]{\bfseries Alexandra Kublikova}
\author[]{\bfseries Henry Plutz}
\author[]{\bfseries Benno Stein}

\affil[]{Bauhaus-Universit{\"a}t Weimar, Germany}

\maketitle

\begin{abstract}
Large language models have increased the need to mark AI-generated text to combat disinformation and other abuses. Watermarking generated text, however, solves only part of the problem, since not all language models are watermarked and watermarks are easy to remove. A better solution to the problem is to mark genuine human text instead. However, that requires embedding a watermark into existing text \textit{post hoc}. Many suitable text watermarks were proposed before the advent of large language models. Yet, few post-hoc watermarks that use state-of-the-art language technology exist, and generation-time watermarks, while adaptable, are ill-suited to the task. This paper proposes TraitMark, a new training-free and robust semantic post-hoc watermark that combines high detection rates with high text quality and can be detected using a theoretically grounded null hypothesis.
\end{abstract}

\section{Introduction}

Text watermarking is a method for proving the provenance of a text by embedding an imperceptible statistical signature in a text. Given the correct secret key, the signature can be detected, and the text can be distinguished from a non-watermarked one at a set error probability. While digital watermarking techniques have typically been associated with audio or video content, text watermarking also has a decade-long history \citep{topkara:2005,kamaruddin:2018}. With the introduction of large language models (LLMs), the field has recently experienced a renaissance, and many new watermarking approaches for marking generated text have been proposed since.

With LLMs driving a majority of text watermarking research today, we now distinguish primarily between two kinds of watermarks: \textit{generation-time watermarks}, which are trained into the model or are applied during token sampling, and \textit{post-hoc watermarks}, which can be embedded into an existing text. We can further distinguish roughly between \textit{lexical} watermarks, which change the surface form of a text, and \textit{semantic} watermarks, which change the text at a deeper semantic level. Of the two, lexical generation-time watermarks are by far the most pervasive form today, but semantic watermarks offer unique advantages in terms of versatility and robustness against text changes. While watermarking LLMs is useful, its utility for combating false information is limited by its deployment at the source. Post-hoc watermarks, on the other hand, are not bound to a generative model and allow us to mark not only what is fake but, more importantly, what is real. In theory, any generation-time watermark can be turned post-hoc by instructing a watermarked LLM to paraphrase an existing text. In practice, however, they make for poor post-hoc watermarks \citep{fernandez:2026}. A full paraphrase, though easy to generate, suffers from concept drift, and sentence-level paraphrasing interrupts watermarks designed for continuous token streams. We thus call these \textit{pseudo-post-hoc}. Dedicated post-hoc watermarks are still rare and underdeveloped. PostMark \citep{chang:2024d}, e.g., often fails to mark a text evenly, substantially increases its length, and relies on an empirical detection threshold.

In this paper, we propose TraitMark, a new training-free semantic post-hoc watermark with a grounded null hypothesis and strong detection rates even on short text. By using sentence-level paraphrasing, it ensures even signal dispersion throughout the text and prevents concept drift and text length growth.
In the following sections, we introduce the new watermark, measure its effectiveness, $p$-value calibration, and text quality, compare it to existing semantic watermarks, and test its robustness against attacks.

We release the code written for this study as an open-source library and command-line toolkit.%
\footnote{\url{https://github.com/webis-de/TraitMark}}

\section{Related Work}

\paragraph{Lexical Watermarks.}

Most LLM-based watermarking systems today are generation-time watermarks applied at the lexical token level. An early approach is KGW \citep{kirchenbauer:2023b}, which pseudo-randomly partitions the vocabulary for the next token into a ``green'' list and a ``red'' list, based on the preceding context. Token logits in the green list are biased to appear more often in the text.
SynthID-Text \citep{dathathri:2024} extends this idea, but uses tournament sampling for better detectability and for keeping the watermark unbiased across all keys.
\citet{kuditipudi:2024} discuss the properties of such unbiased watermarks and propose an unbiased watermark that correlates tokens in a text with a pre-defined random sequence. We adopt part of this idea for TraitMark.
Other systems select among several sampled continuations. E.g., WaterMax \citep{giboulot:2024} generates multiple short text chunks and selects the one with the highest cumulative watermark detection score. TraitMark uses a similar approach.

\paragraph{Semantic Watermarks.}

Token-level watermarks are vulnerable to paraphrase attacks, which can be solved by embedding semantic traits into a text instead.
SWAN~\citep{ye:2026} uses an LLM to write text following a set of secret Abstract Meaning Representation \citep[AMR][]{banarescu:2013} templates.
SIR~\citep{liu:2023c} embeds the preceding text and transforms the embedding into logits using a trained model. SemaMark \citep{ren:2024}, likewise, conditions the watermark on semantic context by mapping token embeddings into a segmented two-dimensional embedding ring, which is used to seed a green list.
SemStamp~\citep{hou:2024} and $k$-SemStamp \citep{hou:2024b} partition the entire semantic space using locality-sensitive hashing \citep[LSH][]{charikar:2002} or $k$-means clustering, respectively. It resamples each sentence until it falls into a specific partition determined by the previous sentence. We use LSH for a variant of TraitMark.
SAMark \citep{huo:2026} also partitions the semantic space, but tries to make the partitions depend only on a sentence itself, and not on its context.
Other watermarks use keyed random vectors and selected candidates based on similarity or alignment: SimMark \citep{dabiriaghdam:2025b} greedily regenerates each sentence until its embedding similarity to the previous sentence lies in a predefined interval. SemField \citep{gumma:2026}---published as a preprint during the writing of this paper---derives a pseudo-random Gaussian vector, and greedily selects from a set of sentences the one that maximizes the alignment of all aggregated sentence embeddings with it. SimMark and  SemField are, at heart, based on ideas similar to TraitMark's, but lack its advanced seeding, scoring, and search mechanisms. We use SemStamp and SemField (and adaptations thereof) as baselines.

\paragraph{Lexical Post-Hoc Watermarks.}

So far, all described systems were generation-time watermarks. At best, they could be used as pseudo-post-hoc systems. Real post-hoc watermarks, however, are built to embed a signal into existing text.
The simplest approaches substitute Unicode-lookalike characters, such as whitespace variants \citep{sato:2023}. Others try lexical word substitutions:
\citet{yang:2022} replace words with a BERT model.
\citet{yang:2023} derive pseudo-random binary token encodings, and replace tokens mapped to 0~bits with ones mapped to 1~bits.
DeepTextMark \citep{munyer:2023} uses Word2Vec for synonym replacement and a trained classifier for detection.
\citet{yoo:2023} identify invariant semantic and syntactic anchors that should not change, and identify less important positions via dependency parsing that can be replaced without changing their dependency type.
\citet{hao:2025b} also identify invariant positions, but obtain lexical substitutions from a paraphrasing model.

\paragraph{Post-Hoc Watermarking by Rewriting.}

Unlike lexical post-hoc watermarks that try to replace words or tokens, some systems rewrite the text as a whole.
The simplest method is to prompt LLMs to paraphrase a text while using generation-time watermarking methods \citep{fernandez:2026} as a pseudo-post-hoc watermark.
Waterfall \citep{lau:2024b} is an example that paraphrases a text with a KGW-style watermark, embedding a periodic keyed signal into the logits during decoding in place of red-green listing.
REMARK-LLM~\citep{zhang:2024h} embeds a multi-bit watermark with a trained sequence-to-sequence model, which can be decoded with a jointly trained decoder.
\citet{xu:2025e} also encodes a multi-bit message by using one of two fine-tuned LLM-based paraphrasers for each sentence depending on the bit.
PostMark \citep{chang:2024d} is less invasive and asks an LLM only to embed certain words from a secret list into a text. It then measures at detection time whether unusually many are present. We use PostMark as one of our baselines.

\section{Methodology}\label{methodology}
TraitMark relies on segmentation of the input text into $m$~semantic units. In English text, we use sentences as semantic units. For each sentence $s_i$ from $(s_1,\ldots,s_m)$, we generate a pool $\mathcal C_i $ of likely single-sentence paraphrases, and then calculate unit-normalized embeddings $\mathbf e_{ij}$ of dimensionality~$d$ for each candidate~$s_{ij}$ using an off-the-shelf sentence encoder~$E$:
\begin{equation}
  \mathbf{e}_{ij} = \frac{E(s_{ij})}{\|E(s_{ij})\|_2},\quad s_{ij} \in \mathcal C_i .
\end{equation}
Given a shared secret $K$, a seeding function $\kappa$ reproducibly generates a $d$-dimensional pseudo-random unit key vector~$\boldsymbol\xi_i$ for each sentence $s_i$. We model these key vectors as independent and isotropically distributed. Let $\mathcal T = \mathcal C_1\times \cdots \times \mathcal C_m$ be the set of all candidate sequences, $T = (t_1,\ldots,t_m)$ a specific candidate sequence, $\mathbf E(T)$ its embedding sequence, and $\boldsymbol\Xi(T) = (\boldsymbol\xi_1(T),\ldots,\boldsymbol\xi_m(T))$ the sequence of key vectors. The watermarked text $(\hat{s}_1,\ldots,\hat{s}_m)$ is chosen from $\mathcal T$ according to a real-valued scoring function $\psi$:
\begin{equation}
  (\hat{s}_1,\ldots,\hat{s}_m)
  \in \operatorname*{arg\,max}_{T \in \mathcal T}
  \psi\bigl(\mathbf E(T); \boldsymbol\Xi(T)\bigr) .
\end{equation}
Depending on the type of seeding function, the key vectors $\boldsymbol\xi_i$ can depend on the candidate sequence $T$ (expressed as $\boldsymbol\xi_i(T)$). For readability, we write $\boldsymbol\xi_i$ without arguments from here on, as the dependence is clear from context. In the following sections, we propose three seeding and two scoring functions.

\subsection{Seeding Functions}

A seeding function~$\kappa$ generates a $d$-dimensional random unit key vector for each sentence~$s_i$ of a sequence~$T$ of $m$~sentences. Paraphrases are then chosen from a set of candidates so that they maximize a scoring function $\psi$ of these key vectors.

\paragraph{Positional.} A positional seeding function assigns a unit key vector to the input sentence at position~$i$:
\begin{equation}
  \kappa_\mathrm{pos}(i; K)
  = \frac{\mathbf z_i(K)}{\|\mathbf z_i(K)\|_2} ,
  \quad
  \mathbf{z}_i \overset{\mathrm{iid}}{\sim} \mathcal{N}(\mathbf 0, I_d) ,
\end{equation}
where $\mathbf z_i(K)$ is a pseudo-random vector with components drawn reproducibly from a standard Gaussian keyed by~$K$. Since all key vectors are drawn independently, this seeding scheme introduces no dependencies and is unbiased in the key space. However, of the three proposed seeding functions, it is also the least robust against text modifications, since any sentence insertion, deletion, or merge desynchronizes the watermark. As a countermeasure, we adopt the dynamic programming sequence alignment scheme by \citet{kuditipudi:2024} as described in \autoref{positional-seeding}.

\paragraph{LSH.} Locality sensitive hashing \citep{charikar:2002} is used by \citet{hou:2024} in SemStamp to partition the semantic space by means of hyperplanes, enabling red-green-list-style watermarking. However, instead of trying to sample from a specific region, we can also use it to seed the next key vector. Starting with the second sentence ($i > 1$), we derive $\boldsymbol\xi_i$ from standard Gaussian $\mathbf z$ keyed by~$K$ using a binary hash signature of the previous sentence embedding $\mathbf e_{i-1}$ from $b$ hyperplanes $\mathbf h_1,\ldots,\mathbf h_b$:
\begin{equation}
  \begin{aligned}
    H(\mathbf e)
      &= \bigl([\mathbf h_\ell^\top\mathbf e > 0]
         \bigr)_{\ell=1}^{b}, \\
    \kappa_\mathrm{lsh}(\mathbf e; K)
      &= \frac{\mathbf z(H(\mathbf e); K)}
              {\|\mathbf z(H(\mathbf e); K)\|_2}.
  \end{aligned}
\end{equation}
Key vectors for $i > 1$ are derived with LSH seeding. For $i = 1$, we fall back to positional seeding:
\begin{equation}
  \boldsymbol\xi_i =
  \begin{cases}
    \kappa_\mathrm{pos}(1; K), & i = 1, \\
    \kappa_\mathrm{lsh}(\mathbf e_{i-1}; K),
      & i > 1.
  \end{cases}
\end{equation}
For increased robustness, we use only paraphrase candidates that satisfy the boundary constraint
\begin{equation}
  \min_{\ell=1,\ldots,b}
  \bigl|\mathbf h_\ell^\top \mathbf e_{ij}\bigr| \geq \gamma.
\end{equation}
LSH signatures are usually quite short (a few bits only) to be robust. With more hyperplanes, fewer candidates will satisfy the boundary constraint. Hence, the space of possible next key vectors is also small. Since this is a fundamental limitation, we do not recommend this scheme in practice, but include it for comparison with SemStamp.

\paragraph{Fourier Features.}
We can achieve a stable self-synchronizing watermark fully without discrete hash boundaries by using smooth random Fourier features \citep{rahimi:2007}.

Given a bandwidth parameter $\sigma > 0$, we generate pseudo-random frequencies $\mathbf w_1,\ldots,\mathbf w_d$ and phases $\beta_1,\ldots,\beta_d$ keyed by~$K$:
\begin{equation}
  \mathbf w_\ell \overset{\mathrm{iid}}{\sim} \mathcal N(\mathbf 0,\sigma^{-2}I_d),
  \qquad
  \beta_\ell \overset{\mathrm{iid}}{\sim} \operatorname{Unif}(0,2\pi).
\end{equation}
Then, for an embedding~$\mathbf e$, the seeding function is
\begin{equation}
  \begin{aligned}
    \mathbf f(\mathbf e)
      &= \bigl(\cos(\mathbf w_\ell^\top\mathbf e+\beta_\ell) \bigr)_{\ell=1}^{d}\,, \\
    \kappa_\mathrm{fourier}(\mathbf e; K)
      &= \frac{\mathbf f(\mathbf e)}{\|\mathbf f(\mathbf e)\|_2}.
  \end{aligned}
\end{equation}
Before normalization, the expected inner product of the random Fourier feature vectors is a scaled Gaussian RBF kernel:
\begin{equation}
  \frac{2}{d}\,
  \mathbb E\!\left[
    \mathbf f(\mathbf e)^\top\mathbf f(\mathbf e')
  \right]
  =
  \exp\!\left(
    -\frac{\|\mathbf e-\mathbf e'\|_2^2}{2\sigma^2}
  \right).
\end{equation}
The bandwidth parameter controls the sensitivity of the key vector to changes in the embedding, with larger values producing more similar keys for nearby embeddings. In this paper, we use $\sigma = 0.5$. As with LSH, we derive $\boldsymbol\xi_i = \kappa_\mathrm{fourier}(\mathbf e_{i-1} ; K)$ for $i > 1$, and use positional seeding for $i = 1$.

Unlike positional seeding, Fourier seeding can violate the independence assumption of key vectors, which may lead to ill-calibrated $p$-values. We test the empirical null calibration in \autoref{null-calibration}.

\subsection{Scoring Functions}

A scoring function~$\psi$ combines the unit embeddings and key vectors into an observation score.

\paragraph{Ordinary.} Ordinary scoring measures the dot product between an embedding vector and its paired key vector:
\begin{equation}
  \psi_\mathrm{ord}(\mathbf e_i,\boldsymbol\xi_i)
  = \mathbf e_i^\top\boldsymbol\xi_i.
\end{equation}
Since both are unit vectors, the score is their cosine similarity. With a two-sided test, we aim for a large absolute value. For embedding a watermark, we therefore evaluate this function in both directions, and choose the one with a larger aggregate value. For seeding methods other than \textit{positional}, we use beam search to further optimize this aggregate given the available candidate pool.

Under the null hypothesis, the key vectors are independent of the sentences and uniformly distributed on the unit sphere. Thus, for $d$-dimensional vectors, the null expectation and variance are
\begin{align}
  \begin{aligned}
    \mathbb E_0[\psi_\mathrm{ord}(\mathbf e_i,\boldsymbol\xi_i)] &= 0, \\
    \operatorname{Var}_0(\psi_\mathrm{ord}(\mathbf e_i,\boldsymbol\xi_i)) &= \frac1d .
  \end{aligned}
\end{align}
\paragraph{Contrastive.} As an alternative to ordinary scoring, we can use a contrastive objective, which uses the differences between two adjacent embeddings:
\begin{align}
  \begin{aligned}
    &\psi_\mathrm{con}
      (\mathbf e_{i-1},\mathbf e_i; \boldsymbol\xi_{i-1},\boldsymbol\xi_i) \\
    &\quad =
      (\mathbf e_i-\mathbf e_{i-1})^\top (\boldsymbol\xi_i-\boldsymbol\xi_{i-1}).
  \end{aligned}
\end{align}
The contrastive score can change candidate rankings, cancel out systematic key-dependent biases in the embedding space, and ideally produce a stronger signal. Under certain circumstances, the contrastive objective can also lower the score's null variance now depends on the similarity of the embeddings, not only on the vector dimensionality. Given independent key vectors, the contrastive null variance is
\begin{equation}
  \operatorname{Var}_0(\psi_\mathrm{con} (\cdot)) = \frac{2}{d}\|\mathbf e_i-\mathbf e_{i-1}\|_2^2.
\end{equation}
For non-overlapping pairs and the same number of sentences, its aggregate is smaller when the cosine similarity between embeddings is greater than~0.5, but can be larger otherwise. We optimize the contrastive objective further with beam search to find an optimal aggregate score for all seeding methods.

Contrastive scoring can be implemented with non-overlapping and with overlapping pairs:
\begin{equation}
  \begin{aligned}
    \mathcal P_{\mathrm{disj}} &= \{(1,2),(3,4),\ldots\},\\
    \mathcal P_{\mathrm{overlap}} &= \{(i,i+1):1\le i<m\}.
  \end{aligned}
\end{equation}
Non-overlapping pairs are statistically the simplest method, but require an even number of sentences. Overlapping pairs do not have this limitation and can also use information from all adjacent sentences. However, adjacent pairs also share a key vector and can therefore be dependent, so we need to account for their covariance. In this paper, we use non-overlapping pairs for positional seeding and overlapping pairs otherwise.

\subsection{Detection}
A watermark embedded with any of the proposed seeding and scoring methods can be detected by aggregating its scores with regard to a shared secret key~$K$. We standardize the watermark's aggregate score and approximate its null distribution with a standard normal distribution.

Let $\mathbf c_i$ be the coefficient associated with key~$\boldsymbol\xi_i$. For \textit{ordinary} scoring, $\mathbf c_i=\mathbf e_i$. For \textit{contrastive} scoring, let $\boldsymbol\Delta_i = \mathbf e_i-\mathbf e_{i-1}$ be an embedding difference. With non-overlapping pairs $\mathcal P_{\mathrm{disj}}$, the coefficients are
\begin{equation}
  \mathbf c_{2k-1}=-\boldsymbol\Delta_{2k} ,
  \quad
  \mathbf c_{2k}=\boldsymbol\Delta_{2k} .
\end{equation}
The coefficient for an unpaired trailing sentence is zero. With overlapping pairs, a key can contribute to up to two pairs. Therefore:
\begin{equation}
  \mathbf c_i
  = \boldsymbol\Delta_i-\boldsymbol\Delta_{i+1} ,
  \quad 1<i<m.
\end{equation}
The boundary coefficients are defined $\mathbf c_1=-\boldsymbol\Delta_2$ and $\mathbf c_m=\boldsymbol\Delta_m$.

We then calculate the watermark score $S$ and the standardized test statistic~$Z$:
\begin{equation}
  S = \sum_{i=1}^{m}\mathbf c_i^\top\boldsymbol\xi_i ,
  \qquad
  Z = \frac{S}{\sqrt{v_0}} \,,
\end{equation}
where $v_0$ is the null variance of $S$:
\begin{equation}
  v_0 = \frac{1}{d}\sum_{i=1}^{m}\|\mathbf c_i\|_2^2 .
\end{equation}
We define $H_0$ as the null hypothesis that the text is independent of the watermark key~$K$. Under the normal approximation, the two-sided $p$-value is
\begin{equation}
  p = 2\Phi(-|Z|) ,
\end{equation}
where $\Phi$ is the standard normal cumulative distribution
function. We reject $H_0$ if $p \leq \alpha$. For this paper, we set $\alpha = 0.01$.

\paragraph{Positional Seeding.}\label{positional-seeding} Following \citet{kuditipudi:2024}, we optionally align the observed sentences with the positional key sequence using dynamic programming to allow for insertions, deletions, and sentence merges. Given an edit budget~$\varepsilon$ and a maximum positional drift~$\delta$, we search for an optimal alignment with at most $\varepsilon$ skipped positions.

Let $\mathcal A_{\varepsilon,\delta}$ be the set of allowed alignments, $S(A;K)$ the total score for alignment~$A$, $g(A)$ the number of skips, and $\lambda=3\sqrt{\operatorname{Var}_0(\psi(\cdot))}$ the skip penalty (\autoref{appendix-alignment-penalty}). We use Monte Carlo random-key sampling \citep{phipson:2010} to calculate a rank-based $p_\mathrm{align}$ using $n$ comparison keys $K_1,\ldots,K_n$.
With $\tau$ denoting the best path within the allowed budget, we calculate $p_\mathrm{align}$ as
\begin{equation}
  \begin{aligned}
    \tau(K)
      &= \max_{A\in\mathcal A_{\varepsilon,\delta}}
         \bigl(|S(A;K)|-\lambda g(A)\bigr), \\
    p_{\mathrm{align}}
      &= \frac{1+\sum_{r=1}^{n} [\tau(K_r)\geq\tau(K)]}{n+1}.
  \end{aligned}
\end{equation}
\paragraph{LSH Seeding.} For LSH seeding, all positions using the same signature also reuse the same key. We must therefore sum their $\mathbf c_i$ coefficients before taking the squared $\ell_2$ norm in the calculation of~$v_0$.

\paragraph{Fourier Seeding.}\label{fourier-seeding} For Fourier seeding, the null variance calculation is an approximation, since the keys can be correlated. To correct for this, we calibrate the aggregate score using the same Monte Carlo sampling method as for positional alignment to calculate a rank-based $p$-value.

As an alternative, we sample random sign vectors that flip the Fourier feature contributions consistently across all sentences. This keeps the magnitudes of the feature contributions constant and is computationally more efficient:
\begin{equation}
  \begin{aligned}
    \boldsymbol\rho_{r,1},
    \boldsymbol\rho_{r,2}
      &\overset{\mathrm{iid}}{\sim}
        \operatorname{Unif}\{-1,+1\}^{d}, \\
    S_r
      &= \mathbf c_1^\top
         (\boldsymbol\rho_{r,1}\odot\boldsymbol\xi_1) \\
       &\quad + \sum_{i=2}^{m}\mathbf c_i^\top
         (\boldsymbol\rho_{r,2}\odot\boldsymbol\xi_i), \\
    p_{\mathrm{sign}}
      &= \frac{1+\sum_{r=1}^{n} [|S_r|\geq |S|]}{n+1}.
  \end{aligned}
\end{equation}

\section{Experiments}

We empirically test the statistical power, calibration of the $p$-values, and robustness against attacks on several datasets of different genres. As baselines, we compare against PostMark \citep{chang:2024d} and two post-hoc adaptations of SemStamp \citep{hou:2024} and SemField \citep{gumma:2026}. For completeness, we also compare against their original generation-time implementations.

\subsection{Datasets}

\begin{table}[t]
\centering
\caption{Number of texts and median of whitespace-delimited words and sentence segments (using pySBD) in the datasets. Values in parentheses are (min, max).}\label{table-dataset-lengths}

\renewcommand{\tabcolsep}{3.5pt}
\footnotesize
\begin{tabularx}{\columnwidth}{@{}X r r@{ }l r@{ }l@{}}
\toprule
\textbf{Dataset} & $N$ & \multicolumn{2}{c}{\textbf{Words}} & \multicolumn{2}{c@{}}{\textbf{Sentences}} \\
\midrule
News        & 200      &     534 & (381--1{,}343)     &  23 & (10--74) \\
Brown       & 308      &     731 & (218--2{,}202)     &  34 & (8--159) \\
Gutenberg   & 468      & 4{,}668 & (2{,}010--6{,}929) & 117 & (21--343) \\
OpenWebText & 4{,}903  &     138 & (100--6{,}866)     &   7 & (5--333) \\
Fanfiction  & 18{,}321 & 1{,}239 & (100--2{,}388)     &  56 & (5--353) \\
\bottomrule
\end{tabularx}
\end{table}

We use five datasets of different genres with heterogeneous lengths and text characteristics to evaluate TraitMark. As the main dataset for evaluating the statistical power, we use a set of 200 hand-picked U.S. news articles from 2021, which were picked to cover a wide range of notable news headlines from that year. For testing the null calibration, we use four more heterogeneous text sources: We select a sample of 308 texts from the Brown corpus \citep{francis:1979}, 468 chapters from various books from Project Gutenberg,%
\footnote{\url{https://gutenberg.org/}}
4{,}903 texts from the OpenWebText dataset \citep{gokaslan:2019}, and 18{,}321 fanfiction samples crawled from \texttt{fanfiction.net} \citep{bevendorff:2021b}. The language of all datasets is English. Texts were segmented into sentences using pySBD \citep{sadvilkar:2020}, and they were filtered to contain at least 100 whitespace-separated words and five sentences. \autoref{table-dataset-lengths} summarizes all five datasets.

\subsection{Statistical Power}

\begin{table}[t]
\centering
\caption{Median $p$-values and $|Z|$-scores, and empirical TPR and FPR (\%) on the News data at~$\alpha=.01$. Unless noted otherwise, variants use 16 beams. Monte Carlo uses 999 resamples. The alignment budget is $\varepsilon=\delta=5$. Note that PostMark's high TPR comes at the price of uncontrolled paraphrases and significant length increases.}\label{table-evaluation}

\renewcommand{\tabcolsep}{1.8pt}
\footnotesize
\begin{tabularx}{\columnwidth}{
  @{}>{\raggedright\arraybackslash}X
  r
  *{3}{>{\raggedleft\arraybackslash}p{2.2em}}@{}
}
\toprule
\textbf{Method}
    & $\boldsymbol p$\ \ \ \ \ \
    & $\boldsymbol{|Z|}$
    & \textbf{TPR}
    & \textbf{FPR} \\
\midrule
Ordinary Scoring \\
\quad Positional (no beam)          & .0068\ \ \ & 2.71 & 59.0 & 0.5 \\
\qquad aligned                      & .016\ \ \ \ \ & 2.76 & 40.0 & 0.5 \\
\quad Fourier                       & \bfseries 6.6$\cdot$\kern-.1ex10\textsuperscript{--6} & \bfseries 4.51 & 98.5 & 4.0 \\
\qquad Monte Carlo (key)            & .001\ \ \ \ \ & \bfseries 4.51 & 90.5 & 0.5 \\
\qquad Monte Carlo (sign)           & .001\ \ \ \ \ & \bfseries 4.51 & 88.0 & \bfseries 0.0 \\
\qquad Whitening (Brown corpus)     & .0011\ \ \ & 3.26 & 74.5 & 2.0 \\
\quad Fourier (no beam)             & .0033\ \ \ & 2.94 & 63.0 & 4.0 \\
\quad LSH (2\,bit)                  & .097\ \ \ \ \  & 1.66 & 5.5 & \bfseries 0.0 \\
\quad LSH (2\,bit, no beam)         & .134\ \ \ \ \ & 1.50 & 3.5 & \bfseries 0.0 \\
\midrule
Contrastive Scoring \\
\quad Positional                    & .00095 & 3.30 & 85.0 & 2.0 \\
\qquad aligned                      & .002\ \ \ \ \ & 3.31 & 83.0 & 1.0 \\
\qquad overlapping pairs            & .00079 & 3.36 & 85.0 & 0.5 \\
\quad Positional (no beam)          & .0011\ \ \ & 3.25 & 84.5 & 2.0 \\
\qquad aligned                      & .002\ \ \ \ \ & 3.27 & 81.5 & 1.0 \\
\quad Fourier                       & 9.4$\cdot$\kern-.1ex10\textsuperscript{--6} & 4.43 & \bfseries 99.5 & 0.5 \\
\qquad Monte Carlo (key)            & .001\ \ \ \ \ & 4.43 & \bfseries 99.5 & 1.0 \\
\qquad Monte Carlo (sign)           & .001\ \ \ \ \ & 4.43 & \bfseries 99.5 & 1.5 \\
\quad Fourier (no beam)             & .0052\ \ \ & 2.80 & 57.0 & 0.5 \\
\quad LSH (2\,bit)                  & .00071 & 3.39 & 82.0 & 0.5 \\
\quad LSH (2\,bit, no beam)         & .033\ \ \ \ \ & 2.13 & 33.5 & 0.5 \\
\midrule\midrule
PostMark                            & -- & -- & \bfseries 100.0 & \bfseries 0.5 \\
SemStamp (post-hoc)                 & \bfseries .0044\ \ \ & \bfseries 2.62 & 57.5 & 1.0 \\
SemStamp (post-hoc, no beam)        & .089\ \ \ \ \  & 1.48 & 24.0 & 1.0 \\
SemField (post-hoc)                 & .187\ \ \ \ \  & 1.32 & 6.5 & 1.0 \\
SemField (post-hoc, no beam)        & .190\ \ \ \ \  & 1.31 & 6.5 & 1.0 \\
\midrule
\gr SemStamp (generation-time)    & \gr 9.9$\cdot$\kern-.1ex10\textsuperscript{--10}\hspace{-.35em} & \gr 6.00 & \gr 99.5 & \gr 2.5 \\
\gr SemField-PL (generation-time) & \gr 8.3$\cdot$\kern-.1ex10\textsuperscript{--6} & \gr 4.46 & \gr 98.0 & \gr 4.5 \\
\bottomrule
\end{tabularx}
\end{table}

The statistical power of the watermark is tested on the News dataset with all proposed seeding and scoring methods. Per sentence, we request ten paraphrase candidates from the OpenAI API%
\footnote{\url{https://developers.openai.com/api/docs}}
using \texttt{gpt-6-luna} as the paraphraser (with reasoning effort \texttt{low}), and \texttt{text-embedding-3-small} as the encoder to produce 128-dimensional embeddings.%
\footnote{We experimented also with 768 and 1{,}536~dimensions, which should reduce the null variance. The attainable watermark score, however, also decreased by roughly the same amount, so the final $Z$-score did not change.}
More candidates can increase the $Z$-score and with it the true positive rate (TPR) of the watermark, but we find ten candidates to be a good compromise between detectability and cost. \autoref{table-evaluation} lists the median $p$-values and absolute $Z$-scores, the true positive rates, as well as the actual observed false positive rates (FPR) on unwatermarked text. A more in-depth null calibration on the other datasets is discussed in \autoref{null-calibration}.

Of all seeding methods, Fourier seeding achieves the highest median $Z$-score and TPR. Except for positional seeding with ordinary scoring or contrastive scoring with non-overlapping pairs (for which a locally optimal selection is also globally optimal), all configurations benefit from a beam search. For Fourier seeding, the TPR rises from 63\,\% to above 90\,\% for ordinary scoring, and from 57\,\% to 99.5\,\% for contrastive scoring. Aligned positional seeding with an edit and drift budget of $\varepsilon=\delta=5$ lowers the TPR on unedited text by about 2--3~points with contrastive scoring, but by 20~points with ordinary scoring. Lower budgets can retain more power on unedited text, but also lower the robustness against desynchronization. Ordinary LSH with 2\,bit performs poorly in terms of power, as it fails to find suitable candidates. Contrastive LSH fares much better, but still worse than the alternatives (though better than post-hoc SemStamp). Larger hashes may yield better results but also require lower stability margins. For a 2-bit hash, we use a margin of~$\gamma=0.01$.

\subsection{Null Calibration}\label{null-calibration}

\begin{table}[t]
\centering
\caption{Null calibration with \texttt{embeddinggemma-300m} at $\alpha=.01$. Within each dataset, statistics are averaged over five keys, followed by a macro average over the five datasets. FPRs are percentages. Max FPR is the maximum observed FPR per configuration. SD is the within-run standard deviation of signed $Z$-scores.}
\label{table-calibration}

\renewcommand{\tabcolsep}{2pt}
\footnotesize
\begin{tabularx}{\columnwidth}{
  @{}>{\raggedright\arraybackslash}X
  *{5}{>{\raggedleft\arraybackslash}p{2.2em}}@{}
}
\toprule
    & \bfseries Mean
    & \bfseries Max
    & \bfseries Mean
    & \bfseries Median
    & \bfseries SD \\

    \bfseries Method
    & \bfseries FPR
    & \bfseries FPR
    & $\boldsymbol{|Z|}$
    & $\boldsymbol{|Z|}$
    & \multicolumn{1}{r@{\hskip.6ex}}{$\boldsymbol{Z}$} \\
\midrule
Ordinary Scoring \\
\quad Positional                        & 0.44 & 1.50 & 0.73 & 0.62 & 0.84 \\
\quad Fourier                           & 25.63 & 86.54 & 1.98 & 1.76 & 1.75 \\
\quad\quad whitened                     & 2.79 & 5.98 & 0.91 & 0.76 & 1.13 \\
\quad\quad Monte Carlo (key)            & 3.41 & 29.06 & 1.98 & 1.76 & 1.75 \\
\quad\quad\quad whitened                & 0.89 & 2.13 & 0.91 & 0.76 & 1.13 \\
\quad\quad Monte Carlo (sign)           & 3.59 & 33.12 & 1.98 & 1.76 & 1.75 \\
\quad\quad\quad whitened                & 1.00 & 2.50 & 0.91 & 0.76 & 1.13 \\
\quad LSH                               & 0.51 & 4.20 & 0.60 & 0.51 & 0.66 \\
\midrule
Contrastive Scoring \\
\quad Positional                        & 1.08 & 2.14 & 0.80 & 0.69 & 1.01 \\
\quad\quad overlapping                  & 1.09 & 3.00 & 0.81 & 0.69 & 1.01 \\
\quad Fourier                           & 0.74 & 1.92 & 0.75 & 0.64 & 0.92 \\
\quad\quad Monte Carlo (key)            & 1.10 & 1.92 & 0.75 & 0.64 & 0.92 \\
\quad\quad Monte Carlo (sign)           & 1.11 & 2.00 & 0.75 & 0.64 & 0.92 \\
\quad LSH                               & 1.24 & 3.25 & 0.82 & 0.70 & 0.99 \\
\bottomrule
\end{tabularx}
\end{table}

\begin{figure}[t]
\includegraphics[width=\columnwidth]{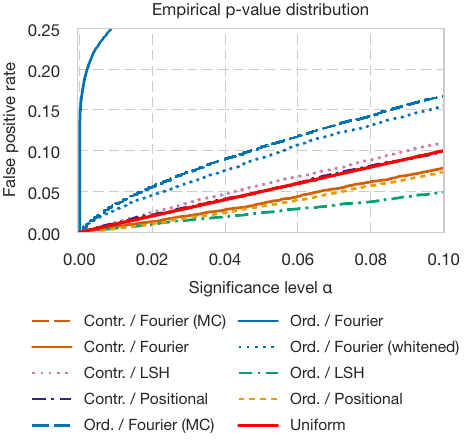}
\caption{Observed $p$-values on unwatermarked text across all datasets and five keys. Fourier seeding with ordinary scoring is severely miscalibrated. All other configurations are mostly well-calibrated or conservative compared to the uniform reference.}\label{null-p-value-distribution-all-datasets}
\end{figure}

On the 200 news texts, most $p$-values seem to be well-calibrated with empirical FPRs between 0.0 and 2.0\,\%, which is consistent with a significance level of $\alpha=.01$ at that sample size. One notable exception is Fourier seeding with ordinary scoring, which is definitely ill-calibrated at an FPR of~4\,\%.

We use a locally hosted \texttt{embeddinggemma-300m} text encoder \citep{schechter:2025} for scoring unwatermarked texts from all five datasets for a more reliable null calibration estimate. Results are reported in \autoref{table-calibration}. \autoref{null-p-value-distribution-all-datasets} shows the observed null $p$-values at different values of~$\alpha$.

We observe the ordinary Fourier miscalibration even more strongly on the larger datasets with a maximum FPR of~87\,\%. The mismatch is key-dependent and persists across datasets. The miscalibration is too strong for Monte Carlo sampling to rectify the $p$-values. Certain keys produce consistently off-center scores in the embedding space, which sum up to very large $Z$-scores. By applying a centering and whitening transformation trained on the Brown corpus sample, the problem is reduced (\autoref{null-p-value-distribution-all-datasets}), but at the cost of detection power (\autoref{table-evaluation}). Contrastive scoring largely eliminates the issue by scoring only differences. At 1.08--1.09\,\%, contrastive positional seeding has only a slightly inflated FPR on all datasets (\autoref{table-calibration}), which is also reflected in its marginally higher-than-expected mean $|Z|$ of 0.80--0.81 (expected: $\mathbb E_0[|Z|]\approx0.798$, $\operatorname{SD}_0(Z)=1$). Contrastive Fourier with an FPR of 0.74, mean $|Z|$ of 0.75 and standard deviation of 0.92 is, on average, slightly conservative. Ordinary LSH is even more conservative. Contrastive LSH is slightly anti-conservative. \autoref{appendix-score-distribution} visualizes the distribution of $Z$-scores over the number of sentences or sentence pairs.

On all datasets, contrastive scoring shows higher consistency across keys, whereas ordinary scoring, where systematic mean shifts in the embedding space do not cancel out, has noisier $Z$-scores, even for positional scoring. We therefore recommend Fourier seeding with contrastive scoring and optional Monte Carlo sampling as the safest default.

\subsection{Baseline Comparisons}\label{baseline-comparisons}
As the primary baseline, we compare TraitMark against PostMark \citep{chang:2024d} using the same OpenAI models. We further implement post-hoc versions of SemStamp \citep{hou:2024} and SemField \citep{gumma:2026}. Both are originally generation-time watermarks, but by paraphrasing existing sentences instead of generating new ones, they can be turned into (pseudo-)post-hoc systems as well.%
\footnote{Given that we fully adapt them, the line between \textit{post-hoc} and \textit{pseudo-post-hoc} watermarks gets blurred here.}
For SemField, we choose the sign direction greedily in the first sentence as in the ``polarity-locked'' variant described in the original paper. For a fairer comparison, we also use beam search for both, even though the original implementations do not. \autoref{table-evaluation} shows results for all three baselines.

PostMark has the highest TPR with a seemingly well-calibrated FPR at the author-suggested presence score threshold of~0.3. An optimal threshold, however, can be derived only empirically (the authors target an empirical FPR of 1\,\%), and is---which is not mentioned by the authors---length-dependent (see \autoref{appendix-postmark-threshold}). PostMark further does not watermark the text evenly and tries to insert potentially unrelated watermark words at all costs. The result is a mean text length increase of 53\,\%, whereas TraitMark watermarks the text evenly and keeps the length almost constant. PostMark retries paraphrases several times, making it several times as costly and giving it a technical advantage over TraitMark's fixed ten candidates. An example paraphrase is provided in \autoref{example-postmark}.

\begin{table*}[th!]

\caption{TPRs (\%) on 200 News texts at $\alpha=.01$ after attacks. PostMark uses threshold~$>.3$. SemStamp and SemField are compared in their original generation-time versions (``gen``) and post-hoc adaptations. Best post-hoc detection rates per row are marked in \textbf{bold}, second-best in \textit{italics}. Ordinary Fourier is grayed out due to its ill-calibrated $p$-values. Sentence boundary attacks do not attack PostMark's scoring objective and are omitted.}\label{table-news-obfuscations}

\footnotesize
\setlength{\tabcolsep}{2.1pt}

\begin{tabularx}{\textwidth}{@{}X *{9}{r} @{\hskip.7em}|@{\hskip.5em} *{6}{r}@{}}
\toprule
& & \multicolumn{4}{c}{\textbf{Ordinary}} & \multicolumn{4}{c}{\textbf{Contrastive}} & \multicolumn{5}{c}{\textbf{Baselines}} \\

\cmidrule(l{2pt}r{2pt}){3-6}\cmidrule(l{2pt}r{5.5pt}){7-10}\cmidrule(l{-2.5pt}){11-15}

&&&&&&&&&
&  & \multicolumn{2}{c}{SemStamp} & \multicolumn{2}{c}{SemField} \\

\textbf{Attack} & \textbf{Rate}
& Pos. & Align. & \gr Four. & LSH
& Pos. & Align. & Four. & LSH
& PostMark & (post) & \gr (gen) & (post) & \gr (gen) \\

\midrule
\Ni Full paraphrase
& -- & 1.5 & 1.0 & \gr 5.5 & 0.0 & 1.0 & \itshape 2.0 & 0.5 & 0.0 & \bfseries 11.5 & 1.5 & \gr 58.5 & 1.0 & \gr 89.5 \\
\midrule

\Nii Synonym replacements   & 5\,\% & 54.0 & 33.0 & \gr 93.5 & 4.0 & 80.5 & 77.0 & \itshape 94.5 & 70.5 & \bfseries 100.0 & 33.0 & \gr 99.0 & 7.0 & \gr 97.5 \\
\phantom\Nii(content words) & 10\,\% & 47.0 & 30.0 & \gr 87.0 & 2.5 & 72.5 & 67.5 & \itshape 87.0 & 53.0 & \bfseries 100.0 & 15.5 & \gr 98.5 & 7.5 & \gr 97.5 \\
                            & 25\,\% & 34.0 & 18.5 & \gr 60.0 & 1.5 & \itshape 57.0 & 51.5 & 51.5 & 23.0 & \bfseries 100.0 & 4.0 & \gr 91.5 & 8.5 & \gr 95.5 \\
                            & 50\,\% & 19.0 & 10.0 & \gr 30.5 & 0.0 & \itshape 31.5 & 23.5 & 16.0 & 9.0 & \bfseries 98.0 & 1.5 & \gr 64.0 & 10.5 & \gr 87.5 \\
\midrule

\Niii Synonym replacements & 5\,\% & 47.0 & 33.5 & \gr 88.5 & 5.5 & 74.5 & 70.0 & \itshape 91.0 & 55.5 & \bfseries 100.0 & 22.5 & \gr 96.5 & 6.5 & \gr 97.0 \\
\phantom\Niii(all words)   & 10\,\% & 41.0 & 24.0 & \gr 77.5 & 1.0 & 64.0 & 56.0 & \itshape 71.5 & 39.0 & \bfseries 99.5 & 13.0 & \gr 96.0 & 9.5 & \gr 97.0 \\
                        & 25\,\% & 24.0 & 8.5 & \gr 38.0 & 1.0 & \itshape 35.5 & 31.0 & 25.0 & 13.5 & \bfseries 99.0 & 7.0 & \gr 77.0 & 10.5 & \gr 90.0 \\
                        & 50\,\% & 9.5 & 7.0 & \gr 9.0 & 0.5 & \itshape 21.5 & 17.0 & 9.5 & 5.0 & \bfseries 92.5 & 0.5 & \gr 45.0 & 12.5 & \gr 70.0 \\
\midrule

\Niv Sentence merges & 2\,\% & 49.0 & 36.5 & \gr 98.5 & 4.5 & 79.0 & \itshape 81.5 & \bfseries 99.5 & \itshape 81.5 & -- & 56.0 & \gr 99.5 & 6.5 & \gr 98.0 \\
                     & 5\,\% & 35.0 & 30.5 & \gr 98.0 & 5.5 & 64.0 & 70.0 & \bfseries 98.0 & \itshape 72.5 & -- & 52.0 & \gr 99.5 & 6.5 & \gr 97.5 \\
                     & 10\,\% & 24.0 & 23.0 & \gr 96.0 & 5.5 & 46.5 & 53.0 & \bfseries 96.5 & \itshape 74.5 & -- & 48.5 & \gr 99.5 & 6.5 & \gr 97.5 \\
                     & 20\,\% & 14.0 & 15.5 & \gr 95.0 & 4.5 & 30.5 & 36.0 & \bfseries 92.5 & \itshape 67.0 & -- & 41.0 & \gr 97.0 & 6.0 & \gr 97.5 \\
\midrule

\Nv First sentence removed
& -- & 0.0 & 17.5 & \gr 96.5 & 4.5 & 14.5 & 34.0 & \bfseries 97.5 & \itshape 69.5 & -- & -- & \gr -- & -- & \gr -- \\

\bottomrule

\end{tabularx}
\end{table*}

SemStamp, on the other hand, fails to embed a watermark into many or most texts. SemField, which requires any text to align with one of two fixed directions, suffers yet more from this problem with a TPR of only 6.5\,\% even after beam search. For comparison, \autoref{table-evaluation} also shows the original SemStamp and SemField (in its polarity-locked variant) implementations prompted with the title and first sentence of the source news article. SemStamp obtains a median $|Z|=6.00$ (highest overall) with a TPR of 99.5\,\% and SemField $|Z|=4.46$ with a TPR of 98.0\,\%. This shows that both watermarks severely restrict the kind of sentences that can be generated, yielding their strong performance from the freedom to deviate from the original input. At least SemField also appears to have a miscalibrated FPR on the News data.

\subsection{Text Quality}

The text quality of the watermarked text depends entirely on the quality of the paraphraser. With a state-of-the-art LLM, the quality of the text should be overall high, and with the single-sentence paraphrase objective, no concept drift can happen. Individual sentences, however, can still be paraphrased incorrectly if the source is ambiguous. To rectify that, we could provide the paraphraser with contextual sentences. For this paper, we paraphrase without context, as we find it sufficient in most cases. With a mean sentence-wise BERTScore \citep{zhang:2019b} of $F_1 = .968\pm.004$ ($\mu\pm\sigma$), and a full-text score of $F_1 = .962\pm.004$, the semantic similarity between original and watermarked texts in the News dataset is very high. An example of a watermarked text is given in \autoref{appendix-example}.

\subsection{Robustness Against Attacks}

After watermarking, we attack the generated News articles by \Ni fully paraphrasing the entire text (using \texttt{gpt-6-luna}), \Nii replacing a percentage of content words or \Niii all words with synonyms obtained from WordNet \citep{miller:1995}, \Niv merging sentence boundaries, or \Nv removing the first sentence. The last two attacks address weaknesses inherent to a sentence-based watermark like TraitMark. Removing the first sentence specifically targets positional seeding without alignment. The results are summarized in
\autoref{table-news-obfuscations}.

A full paraphrase of the entire text (using \texttt{gpt-6-luna}) removes the watermark almost entirely from all configurations and baselines, except PostMark and the generation-time watermarks. Having the simplest scoring rule and a more granular scoring unit (individual words), PostMark is the most robust post-hoc system in all configurations. However, as discussed (\autoref{baseline-comparisons}), this comes at the cost of uncontrolled paraphrases and text length growth, so the numbers are not fully comparable. Under full paraphrasing, 11.5\,\% of the cases remain detectable with PostMark. Synonym replacements barely reduce its performance at all, since enough scored words survive. Contrastive Fourier comes a close second (with contrastive positional having an edge at higher replacement rates). Post-hoc SemStamp and SemField are overall weak baselines. Interestingly, post-hoc SemField even increases its score slightly under synonym attacks, which points to key-dependent scoring and null calibration issues. Generation-time SemField and SemStamp, on the other hand, are by far the strongest against full paraphrasing. However, as discussed earlier, this advantage is bought by introducing concept drift and cannot be maintained under stricter paraphrasing constraints. Given SemField's potentially miscalibrated null distribution, its reported TPR may also be inflated.

Of all tested configurations, contrastive Fourier is able to tolerate the most substitutions and even sentence boundary violations, making it the most robust against most types of attacks. Only at higher attack rates can contrastive positional seeding (with non-overlapping pairs) overtake it in certain cases. With contrastive scoring, sequence alignment can recover from the removal of the first sentence in some cases, and outperforms unaligned scoring for sentence merges at all rates. With ordinary scoring, it also pays off in the former case, but loses power or only breaks even otherwise.

\section{Conclusion}
We propose TraitMark, a new semantic post-hoc text watermark. TraitMark chooses a key vector for each sentence based on a seeding function, and then selects a paraphrase from a set of candidates according to the key vector and a scoring function. We propose three seeding functions and two scoring functions, of which contrastive scoring with random Fourier feature seeding performs best. Existing semantic watermarks like PostMark or SemStamp achieve impressive power and robustness, but they actually do not produce faithful paraphrases or generations. Under constrained meaning-preserving paraphrasing, TraitMark achieves the highest statistical power while preserving the text quality and providing well-calibrated $p$-values.

\section*{Limitations}

The evaluation of the statistical power, text quality, and attacks is limited to the 200 English texts from the News dataset (though we cursorily performed further successful experiments not described in this paper). The calibration of $p$-values is conducted on a broader dataset, but is still limited to English text of a small variety of genres and domains. 

Paraphrasing was evaluated only with a single model at low reasoning effort and without additional context. While the high BERTScores indicate a high semantic overlap with the original, they are not an adequate substitute for text quality. The examples we reviewed all appeared to be of high quality and true to the original, but a deeper assessment may be needed. Further studies on how adding more context can improve paraphrase quality, but potentially also limit the watermark's statistical power, should also be conducted.

The null approximation relies on independence assumptions about the key vectors, which may be violated with Fourier seeding. Systematic structure in the data or embedding space can therefore produce ill-calibrated $p$-values, as we have shown in the example of Fourier seeding with ordinary scoring. This bias could be largely eliminated in our experiments with contrastive scoring or by centering and whitening the embedding vectors. However, neither gives technical guarantees for good calibration, and training a whitening transform depends on a well-chosen, representative holdout dataset. Our calibration evaluation also includes the Brown dataset we used for this purpose. So, part of the evaluation is not fully independent under whitening. Moreover, the calibration of $p$-values is measured with only five keys. Tests with a larger number of keys will give a better estimate.

Monte Carlo sampling has been shown to improve calibration in our experiments. However, it can only provide an estimate of the null distribution for a single text that may not accurately describe the distribution across multiple texts. Its resolution also depends on the number of resamples. At the 999 resamples we use, the lowest resolvable $p$-value is~.001.

\section*{Acknowledgments}
Supported by the BMFTR Project LANTMARK: Potential and limitations of LLMs for applications in Watermarking of text and spoken language. Funding ID 16KIS2307K.

\bibliography{acl27-posthoc-watermarking-lit}

\clearpage
\appendix

\section{Text Example}\label{appendix-example}

Following is a watermarked version of the beginning of Herman Melville's \textit{Moby Dick}. The text was watermarked using OpenAI's \texttt{gpt-6-luna} (reasoning effort: \texttt{low}) as paraphraser and \texttt{text-embedding-3-small} as encoder with the key~\texttt{42}. Per sentence, ten paraphrases were requested, and the watermark was embedded with Fourier seeding and contrastive scoring using 16 beams.

The original text has a score of $Z=+2.04$ with a corresponding $p$-value of~$p=.041$ under the key \texttt{42} and an average of $|Z|=0.778$ and $p=.536$ across keys \{\texttt{42}, \ldots, \texttt{46}\}. The paraphrased text has $Z=+6.3$, and $p=2.4\cdot10^{-10}$.

\begin{quote}
\textbf{Original:} Call me Ishmael. Some years ago---never mind how long precisely---having
little or no money in my purse, and nothing particular to interest me
on shore, I thought I would sail about a little and see the watery part
of the world. It is a way I have of driving off the spleen and
regulating the circulation. Whenever I find myself growing grim about
the mouth; whenever it is a damp, drizzly November in my soul; whenever
I find myself involuntarily pausing before coffin warehouses, and
bringing up the rear of every funeral I meet; and especially whenever
my hypos get such an upper hand of me, that it requires a strong moral
principle to prevent me from deliberately stepping into the street, and
methodically knocking people's hats off---then, I account it high time to
get to sea as soon as I can. This is my substitute for pistol and ball.
With a philosophical flourish Cato throws himself upon his sword; I
quietly take to the ship. There is nothing surprising in this. If they
but knew it, almost all men in their degree, some time or other,
cherish very nearly the same feelings towards the ocean with me.
\end{quote}

\begin{quote}
\textbf{Watermarked (OpenAI):}
You can refer to me as Ishmael. Years ago---no need to say exactly how long---having
hardly any money in my purse, and nothing in particular to catch my interest
ashore, I thought I'd sail around a bit and see the watery part
pertaining to the world. It's how I drive off my ill temper and
modulating the circulation. Whenever I realize I'm growing gloomy about
the mouth; whenever a drizzly, sodden November lies within my soul; whenever
I find that I automatically pause before coffin warehouses,
bringing up the end of every funeral I come upon; and especially whenever
my despondency gets so firmly hold of me, that it requires a strong moral
rule to keep me from intentionally stepping into the road,
carefully knocking the hats off people---then, I think it high time to
Go out to sea as soon as I'm able to. This is my alternative to pistol and ball.
In a philosophical gesture, Cato casts himself upon his sword; I
quietly bring to the ship. There's nothing unexpected about this. If they
but recognized it, nearly all men of their standing, at some point or other,
share very nearly my feelings toward the ocean.
\end{quote}

\noindent For comparison, the following paraphrase was generated using \texttt{Qwen-3.8-27B} \citep{qwen-team:2026} (reasoning effort: \texttt{low}) and candidates were scored with \texttt{embeddinggemma-300m} \citep{schechter:2025}. At $Z=+6.26$ and $p=3.9\cdot10^{-10}$, the watermark strength is equivalent, but the text quality is noticeably worse.

\begin{quote}
\textbf{Watermarked (Qwen 3.8):}
Call me by the name Ishmael. Years ago---never mind the exact timeframe---having
scant or no money in my purse, and nothing in particular to appeal to me
On land, I thought I'd roam around a bit and take in the watery portion
across the earth. It is a way that I have for driving off the spleen and
directing the circulation. Each time I sense myself becoming gloomy about
the mouth; whenever a sodden, drizzly November lingers within my soul; whenever
I observe I pause without my own choosing before coffin warehouses, and
following at the tail of every funeral I meet; and especially whenever
my hypochondria gain such a dominant position over me that it demands a strong moral foundation
principle to keep me from intentionally stepping into the street, and
methodically sending people's hats flying---then, I take it for past time to
set sail at the earliest opportunity. This is my stand-in for pistol and ball.
With a philosophical flourish Cato drives himself onto his sword; I
make their way to the ship in quiet. This is by no means a shock. If they
but knew this, nearly every man in his rank, at some point in time
feel almost the same way about the sea as I do.
\end{quote}

\noindent Lastly, the same example watermarked with PostMark \citep{chang:2024d} using \texttt{text-embedding-3-large} as embedder and \texttt{gpt-4o} for paraphrasing. The first part of the text is almost completely unchanged, and the model decided to instead invent a long section at the end. This is a very typical PostMark paraphrase. The lack of control makes the watermarked text practically unusable, since the contents can deviate from the original in unexpected ways, the text grows significantly in length, and the watermark signal is distributed unevenly. The example has a high presence score of 0.56, but its length grew by 102 whitespace-delimited words or 51.5\,\%. Insertions and deletions are highlighted.

\begin{quote}
\textbf{Watermarked (PostMark):}\phantomsection\label{example-postmark}
Call me Ishmael. Some years ago---never mind how long precisely---having little or no money in my purse, and nothing particular to interest me on shore, I thought I would \xins{allow myself to }sail about a little and see the watery part of the world. It is a way I have of driving off the spleen and regulating the circulation. Whenever I find myself growing grim about the mouth; whenever it is a damp, drizzly November in my soul; whenever I find myself involuntarily pausing before \xins{grave }coffin warehouses, and bringing up the rear of every funeral I meet; and especially whenever my hypos get such an upper hand of me, that it requires a strong moral \xdel{principle}\xins{belief} to prevent me from deliberately stepping into the street, and methodically knocking people's hats off---then, I \xdel{account}\xins{assume} it high time to get to sea as soon as I can. This is my substitute for pistol and ball. With a philosophical flourish Cato throws himself upon his sword; I quietly take to the ship. There is nothing surprising in this. If they but knew it, almost all men in their degree, some time or other, \xins{continue to }cherish very nearly the same feelings towards the ocean with me.\xins{ They approach the sea with an emphasis on its vastness, expecting to find episodes of adventure and perhaps even a hint of evil that exists in its depths. Here, life becomes a silent poet, crafting tales that hop between reality and imagination. The sea, like a serial publisher, releases its stories in waves, each more scientific and mysterious than the last, leaving one's hair standing on end with the thrill of the unknown. In a similar tune, the ocean offers a spiritual journey, where each voyage is a chapter in the endless narrative of human experience.}
\end{quote}

\section{Prompts}
\paragraph{Paraphrase Candidates.} Paraphrase candidates were generated with the following prompt sent to \texttt{gpt-6-luna}. We used the OpenAI API's structured output to retrieve a clean JSON response.
\begin{quote}\ttfamily
Generate \{count\} distinct paraphrases of the input. Preserve its language, meaning, facts, and tone.
Keep each paraphrase on one line and preserve the input's sentence boundaries. Rewrite a complete sentence as exactly one sentence and a fragment as a fragment. Keep the same ending punctuation, leaving the ending unpunctuated if the input is.
Rewrite only the supplied text. Return paraphrases without explanations, introductions, or follow-up questions.
Return a JSON object with a "paraphrases" array of exactly \{count\} nonempty strings.
\end{quote}
\noindent Candidates that split into more than one sentence were filtered out. If no suitable candidate could be found, the original sentence was used. We experimented with adaptive retrieval of more candidates in that case, but found a fixed pool of 10--20 candidates to be sufficient in most cases, with 10 being the more economical option.

\paragraph{Paraphrase Attack.} For attacking texts by fully paraphrasing them, we instructed \texttt{gpt-6-luna} with
\begin{quote}\ttfamily
Paraphrase the following text while preserving its meaning:\\\\
\{text\}
\end{quote}
\paragraph{SemStamp and SemField.} For reproduction of the original SemStamp and SemField watermarking systems, which are both generation-time watermarks, we used the following prompt to generate a new article:
\begin{quote}\ttfamily
Archived news article: \\
\{title\} \\\\
\{first sentence\}
\end{quote}
\noindent The original implementations use (different checkpoints of) \texttt{OPT-1.3B}, which is a non-instruction-tuned langauge model with a very limited context size. Therefore, we did not instruct the model to paraphrase the full text in a pseudo-post-hoc manner, but instead asked it to generate a new article from the headline and the first sentence.

\section{PostMark Detection Threshold}\label{appendix-postmark-threshold}

\begin{figure}[t]
\includegraphics[width=\columnwidth]{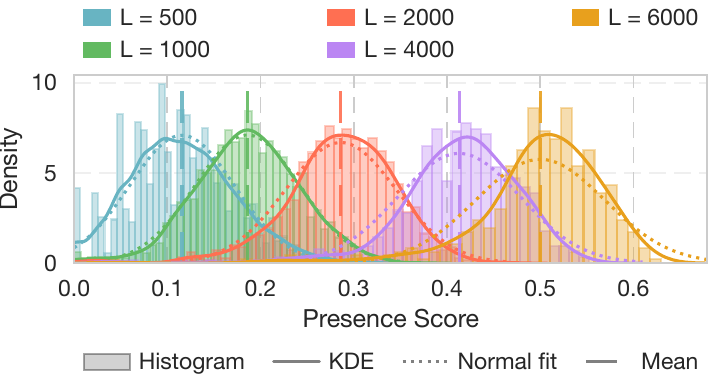}
\caption{Empirical PostMark presence scores for five text length buckets on unwatermarked OpenWebText (in tokens). The original paper uses only a fixed detection threshold of~0.3 obtained empirically at a FPR of~1\,\%, but fails to mention that the presence score null distribution depends on the length of a text.}\label{postmark-dist-openai-openwebtext}
\end{figure}

\begin{figure}[t]
\includegraphics[width=\columnwidth]{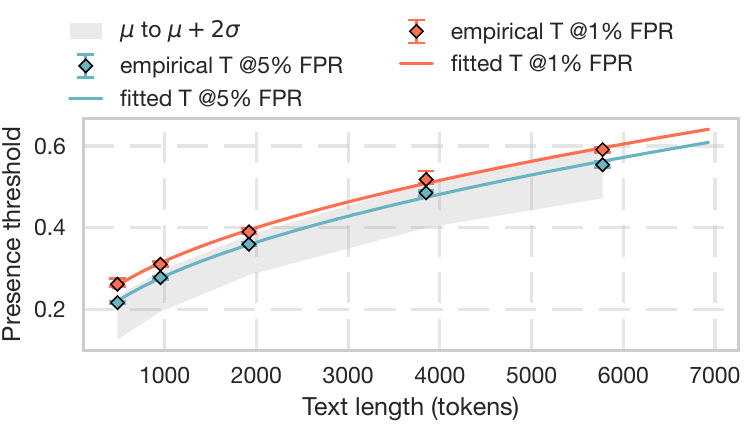}
\caption{Empirical best fit of PostMark presence scores with regard to text length. The presence score distribution follows roughly a square root function.}\label{postmark-threshold-function}
\end{figure}

PostMark detects a watermark by constructing a text-dependent word list and then scoring how many of the words from the list appear in the text. The original paper \citep{chang:2024d} only mentions an exemplary fixed detection threshold of~0.3 in Figure~1, presumably an experimental result at a set empirical target FPR of~1\,\%. This threshold is accurate for a certain type of text, but it does not hold in general. With growing text length, the probability of any word appearing in the text grows, independently of the watermark. \autoref{postmark-dist-openai-openwebtext} shows the empirical distribution of presence scores at different text lengths for the example of the OpenWebText dataset \citep{gokaslan:2019} (we reproduced the same in other datasets).
The minimum viable detection threshold (at 1\,\% and 5\,\% FPR) grows approximately with a square root function of the shape $a + b\sqrt{L}$ for a text length $L$ and empirically fitted coefficients $a$ and~$b$ (\autoref{postmark-threshold-function}). An accurate detection threshold should therefore be a function of the text length, not a fixed threshold.

\section{Reproducibility}

\begin{table}[t]
\centering
\caption{Reproduction of three configurations from \autoref{table-evaluation} using \texttt{Qwen-3.8-27B} and \texttt{embeddinggemma-300m} for comparison with \autoref{table-evaluation}. The ``OpenAI paraphrase'' configuration is a mix of \texttt{gpt-6-luna} as paraphraser and \texttt{embeddinggemma-300m} as embedder. All configurations use beam search with 16~beams. Reported values are median $p$-values, median $|Z|$-scores, empirical true-positive (TPR), and false-positive rates (FPR) in percent on the News dataset at~$\alpha=.01$. Monte Carlo configurations use 999 resamples.}\label{table-evaluation-qwen}
\renewcommand{\tabcolsep}{1.8pt}
\footnotesize
\begin{tabularx}{\columnwidth}{@{}>{\raggedright\arraybackslash}X r *{3}{>{\raggedleft\arraybackslash}p{2.2em}}@{}}
\toprule
\textbf{Method} & $\boldsymbol p$\ \ \ \ \ \ \ & $\boldsymbol{|Z|}$ & \textbf{TPR} & \textbf{FPR} \\
\midrule
Ordinary Scoring \\
\quad Positional                  & .043\ \ \ \ \ & 2.03 & 26.0 & 0.5 \\
\midrule
Contrastive Scoring \\
\quad Positional                  & .0046\ \ \ & 2.83 & 61.5 & \bfseries 0.0 \\
\quad Fourier                     & .00069 & 3.39 & 88.5 & 0.5 \\
\qquad Monte Carlo (key)          & .001\ \ \ \ \ & 3.39 & 92.5 & 0.5 \\
\qquad Monte Carlo (sign)         & .001\ \ \ \ \ & 3.39 & 92.5 & 1.0 \\
\quad Fourier (OpenAI paraphrase) & \bfseries .00017 & \bfseries 3.76 & 96.0 & 0.5 \\
\qquad Monte Carlo (key)          & .001\ \ \ \ \ & \bfseries 3.76 & \bfseries 97.5 & 1.0 \\
\qquad Monte Carlo (sign)         & .001\ \ \ \ \ & \bfseries 3.76 & 97.0 & 1.0 \\
\bottomrule
\end{tabularx}
\end{table}

For reasons of simplicity and to obtain state-of-the-art paraphrases and embeddings, we used OpenAI models in this paper primarily. We do, however, acknowledge that closed models hamper reproducibility, especially once those models are retired upstream. For that reason and to save costs when rerunning experiments, our experimental software keeps a cache of all generated embeddings (but not the paraphrases). The cache is released alongside the software and allows exact reproduction of all watermarking scores reported in this paper.

The null calibration experiments were already run using a local \texttt{embeddinggemma-300m} to save costs. To further demonstrate that TraitMark does not inherently rely on specific properties of the OpenAI models, we also reproduce a subset of the reported configurations from \autoref{table-evaluation} with a \texttt{Qwen-3.8-27B} paraphraser \citep{qwen-team:2026}. The results are shown in \autoref{table-evaluation-qwen}. The median $Z$-scores and TPRs are lower than in the main experiments but still high (with the exception of ordinary positional). Much of this can be attributed to \texttt{Qwen-3.8-27B} being a worse paraphraser: The model simply fails to produce a sufficient number of valid candidates for more sentences than the OpenAI model. This could possibly be counteracted by requesting more candidates, providing more context, increasing the reasoning level, or optimizing the prompt. For comparison, we also report a mixed configuration where we use \texttt{gpt-6-luna} as the paraphraser and \texttt{embeddinggemma-300m} as the embedder. The resulting absolute $Z$-scores are significantly higher and much closer to (but not fully on par with) the main experiments. Monte Carlo sampling narrows the gap between the observed TPRs to only a few points, but with both already being close to 100\,\%, this may in part reflect a ceiling effect.

\section{Alignment Skip Penalty}\label{appendix-alignment-penalty}

\begin{table}[t]
\centering
\caption{TPRs (\%) of aligned positional seeding on 200 News texts at $\alpha=.01$ for different skip penalties~$\lambda$, given as multiples of the single-sentence(-pair) null standard deviation $\sigma_0=\sqrt{\operatorname{Var}_0(\psi(\cdot))}$. ``Fixed'' is the unaligned score. The best TPR per row is marked in \textbf{bold}. Since many values are quite close, the exact ranking can change due to Monte Carlo noise. No single column is a clear winner, but $\lambda=3\kern.1ex\sigma_0$ or $\lambda=4\kern.1ex\sigma_0$ appear to be a good compromise.}\label{table-alignment-penalty}

\renewcommand{\tabcolsep}{2.1pt}
\footnotesize
\begin{tabularx}{\columnwidth}{@{}>{\raggedright\arraybackslash}X *{7}{r}@{}}
\toprule
& & \multicolumn{6}{c}{$\boldsymbol{\lambda/\sigma_0}$} \\
\cmidrule(l{2pt}){3-8}
\textbf{Attack} & \textbf{Fixed}
& \multicolumn{1}{c}{0}
& \multicolumn{1}{c}{1}
& \multicolumn{1}{c}{2}
& \multicolumn{1}{c}{3}
& \multicolumn{1}{c}{4} 
& \multicolumn{1}{c}{10} \\
\midrule
\multicolumn{8}{@{}l}{Ordinary Scoring} \\
\quad \itshape None & \bfseries 59.0 & 9.5 & 11.5 & 28.5 & 40.0 & 50.0 & \bfseries 59.0 \\
\cmidrule(l{.92em}){1-8}
\quad First sent.\ rem. & 0.0 & 9.5 & 11.5 & 15.0 & \bfseries 17.5 & 17.0 & 3.0 \\
\quad Sent.\ merge 2\,\% & \bfseries 49.0 & 7.0 & 12.5 & 24.5 & 36.5 & 44.5 & 46.0 \\
\quad Sent.\ merge 5\,\% & 35.0 & 9.0 & 12.0 & 20.0 & 30.5 & \bfseries 35.5 & 34.0 \\
\quad Sent.\ merge 10\,\% & 24.0 & 11.0 & 12.5 & 18.5 & 23.0 & \bfseries 28.0 & 24.5 \\
\quad Sent.\ merge 20\,\% & 14.0 & 8.0 & 10.0 & 15.5 & 15.5 & \bfseries 16.0 & 13.0 \\
\quad Syn.\ content\ 10\,\% & \bfseries 47.0 & 6.5 & 9.5 & 19.5 & 30.0 & 36.5 & 43.0 \\
\quad Syn.\ all 10\,\% & \bfseries 41.0 & 6.5 & 9.0 & 13.5 & 24.0 & 32.0 & 39.0 \\
\midrule
\multicolumn{8}{@{}l}{Contrastive Scoring} \\
\quad \itshape None & \bfseries 85.0 & 27.5 & 50.0 & 73.5 & 83.0 & 84.0 & 84.5 \\
\cmidrule(l{.92em}){1-8}
\quad First sent.\ rem. & 14.5 & 20.5 & 31.5 & \bfseries 39.0 & 34.0 & 31.0 & 13.0 \\
\quad Sent.\ merge 2\,\% & 79.0 & 25.5 & 48.0 & 70.0 & 81.5 & \bfseries 83.5 & 80.5 \\
\quad Sent.\ merge 5\,\% & 64.0 & 26.5 & 43.5 & 61.5 & 70.0 & \bfseries 72.0 & 62.0 \\
\quad Sent.\ merge 10\,\% & 46.5 & 22.5 & 40.5 & \bfseries 54.5 & 53.0 & 51.5 & 45.0 \\
\quad Sent.\ merge 20\,\% & 30.5 & 14.0 & 26.5 & 36.0 & 36.0 & \bfseries 37.0 & 31.0 \\
\quad Syn.\ content 10\,\% & \bfseries 72.5 & 17.5 & 41.0 & 62.5 & 67.5 & 69.5 & 69.5 \\
\quad Syn.\ all 10\,\% & \bfseries 64.0 & 14.5 & 27.5 & 48.5 & 56.0 & 61.0 & 62.0 \\
\bottomrule

\end{tabularx}
\end{table}

The skip penalty~$\lambda$ for aligned positional seeding (\autoref{positional-seeding}) controls how much a skip must be worth for consideration. Any choice of $\lambda$ yields a valid $p$-value, but a wrong choice can cost substantial statistical power. If the penalty is too low, the edit budget is spent on noise in the observations. If the penalty is too high, the alignment search becomes less effective, as it approaches the original fixed path score.

As a baseline penalty, we set the single-observation (sentence or sentence pair) null standard deviation $\sigma_0=\sqrt{\operatorname{Var}_0(\psi(\cdot))}$, and explore multiples of it on the News dataset. \autoref{table-alignment-penalty} shows the TPRs for factors $\lambda/\sigma_0 \in \{0,1,2,3,4,10\}$ in contrast to the unaligned fixed path TPR. No single configuration performs best, but as a good compromise, we choose $\lambda/\sigma_0=3$ for this paper. Note that this factor was obtained on the same evaluation dataset we also report the main results on. It is therefore most likely an optimistic choice that should be treated with caution. The optimal value can also depend on the allowed edit budget and the type and frequency of expected sentence boundary changes. Further tests on an independent holdout set are warranted.

\section{Resources Used}
The main experiments were conducted using \texttt{gpt-6-luna} and \texttt{text-embedding-3-small}, which, at the time of writing, are OpenAI's current-generation budget causal and encoder models. Generating the paraphrases and embeddings needed for watermarking the 200 texts of the News dataset typically costs less than \$1--2 in batch mode, with the embedding part being mere cents. From pre-studies and early software development to final experiments, we spent around \$70 in total.

Further experiments were conducted using a locally hosted \texttt{Qwen-3.8-27B} on one NVIDIA H100 and multiple instances of \texttt{embeddinggemma-300m} on three GTX\,1080\,Ti. Including the calibration measurements, the experiments ran for about 12~hours in total.

\clearpage
\onecolumn
\twocolumn[{
\section{Distribution of Scores}\label{appendix-score-distribution}

\captionsetup{hypcap=false}

\includegraphics[width=\textwidth]{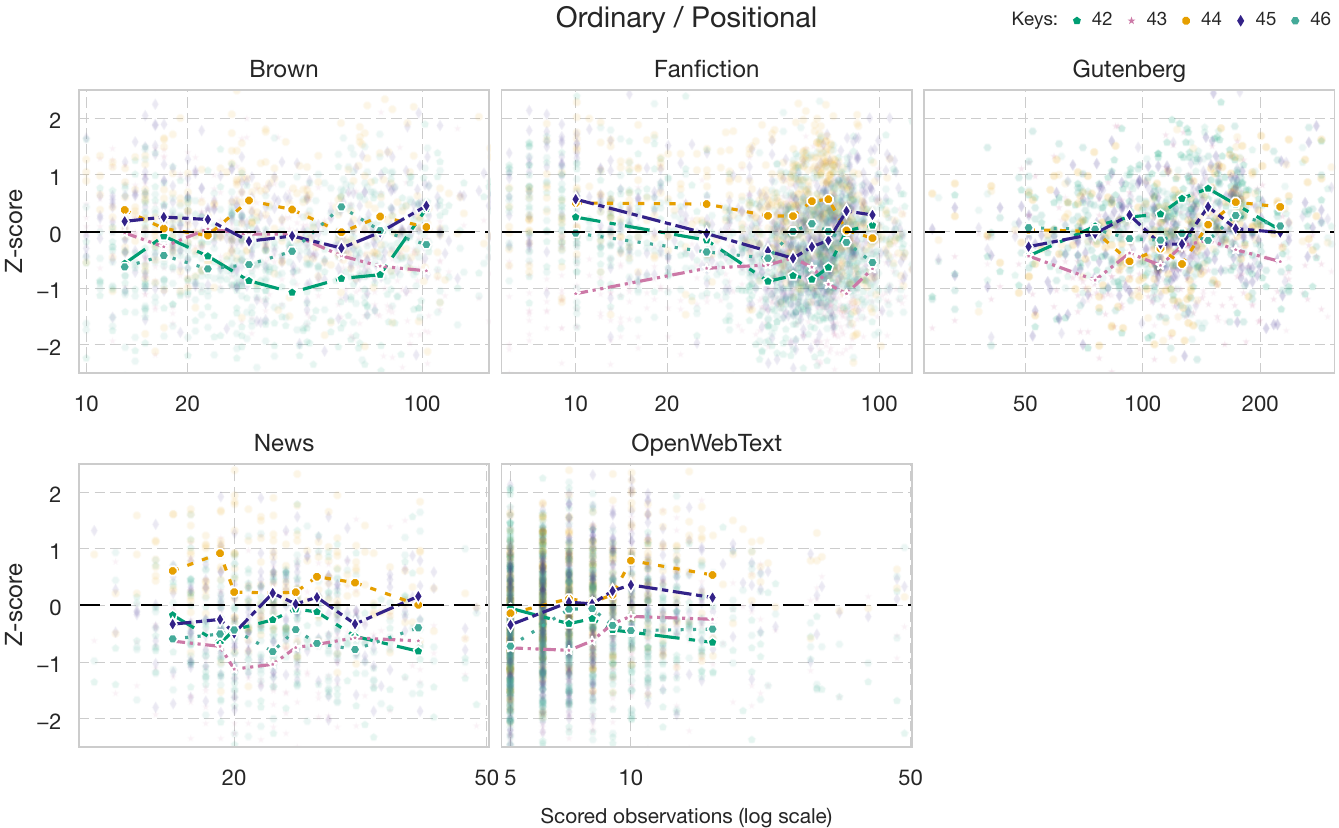}
\captionof{figure}{Distribution of ordinary scores over five keys using positional seeding with regard to number of scored observations (here: sentences). While being the simplest scoring and seeding combination in theory, the $Z$-score distribution is noisy in practice, albeit well-centered around zero.}

\vspace{2em}

\includegraphics[width=\textwidth]{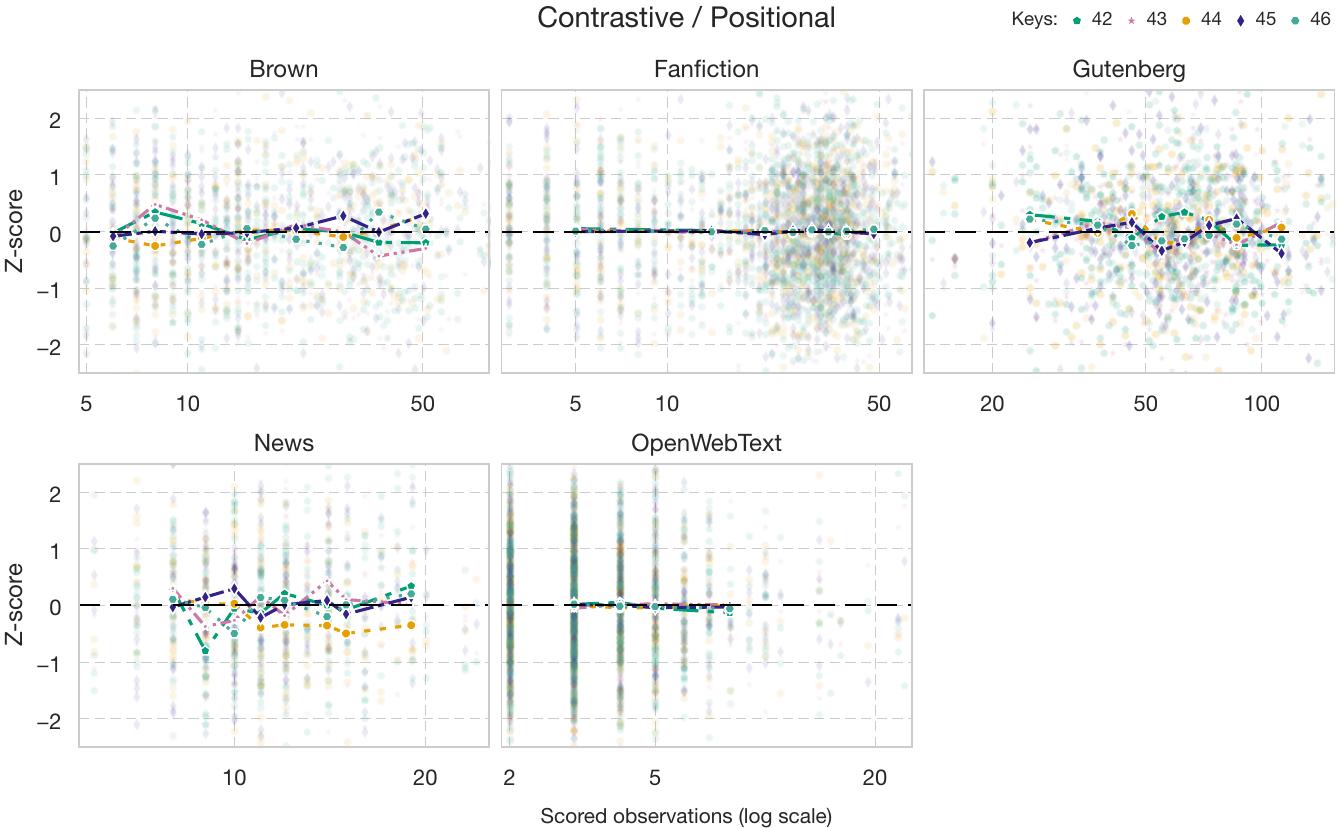}
\captionof{figure}{Contrastive scoring with positional seeding produces the cleanest $Z$ distribution, but also has slightly lower statistical power than Fourier seeding. Positional seeding is also less robust against text modifications.}

\vspace{-2.5em}

}]

\clearpage
\onecolumn
\twocolumn[{
\captionsetup{hypcap=false}

\includegraphics[width=\textwidth]{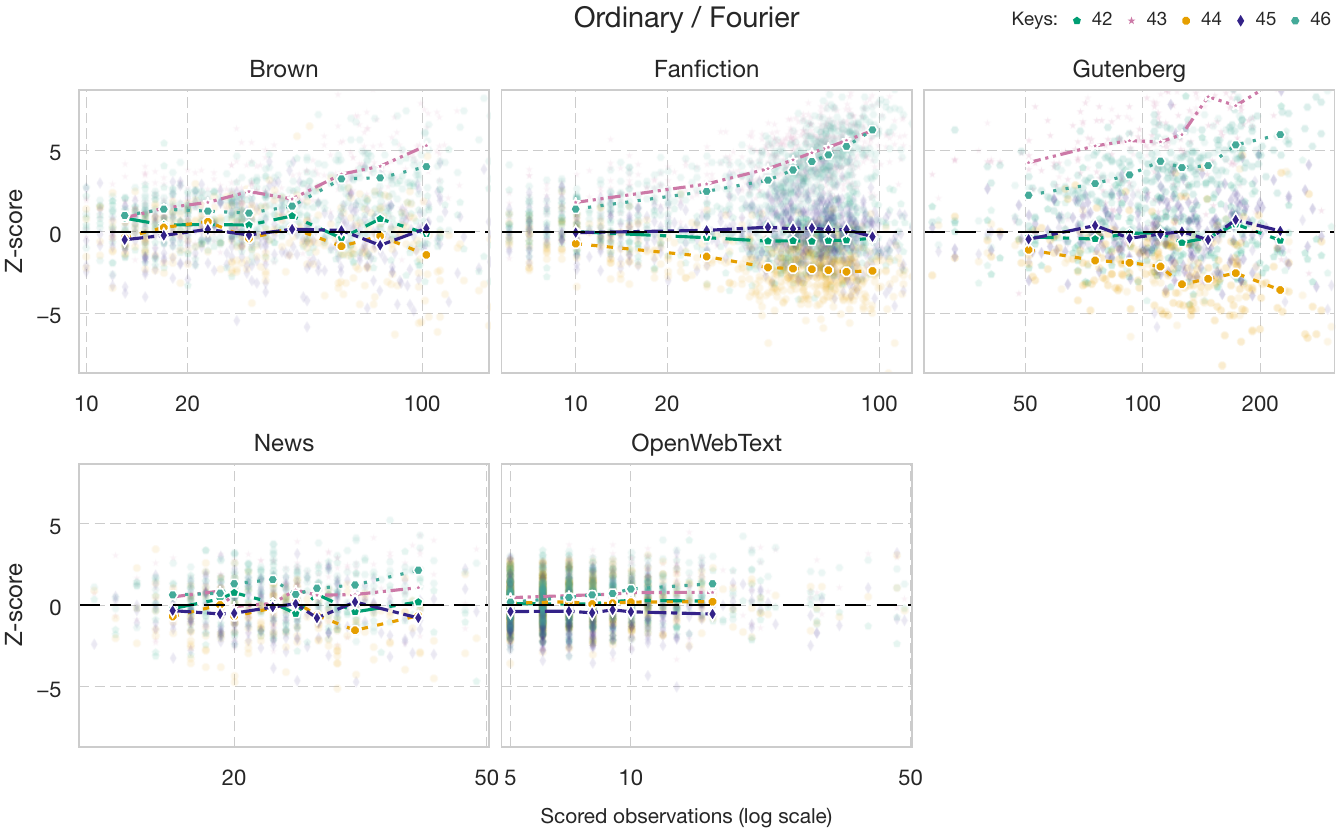}
\captionof{figure}{Distribution of $Z$-scores for Fourier seeding with ordinary scoring on all five datasets. Some seeds produce a consistent bias across datasets leading to poorly calibrated $p$-values.}

\vspace{2em}

\includegraphics[width=\textwidth]{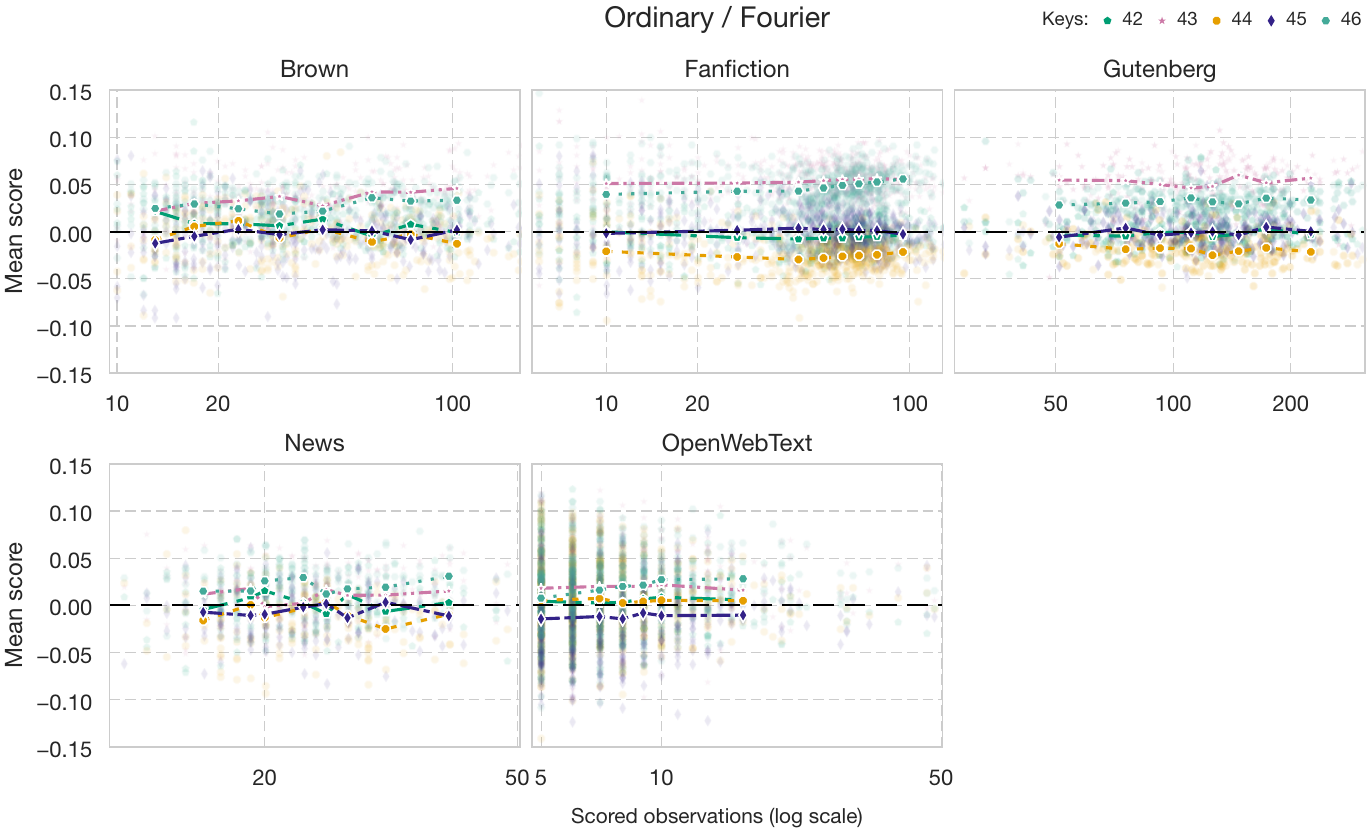}
\captionof{figure}{Distribution of \textit{unnormalized} watermark scores for Fourier seeding with ordinary scoring. The bias is introduced by consistently off-centered aggregate watermark scores before $Z$-normalization. Even a small bias adds up to very large $Z$-scores as text length increases.}

}]

\clearpage
\onecolumn
\twocolumn[{
\captionsetup{hypcap=false}

\includegraphics[width=\textwidth]{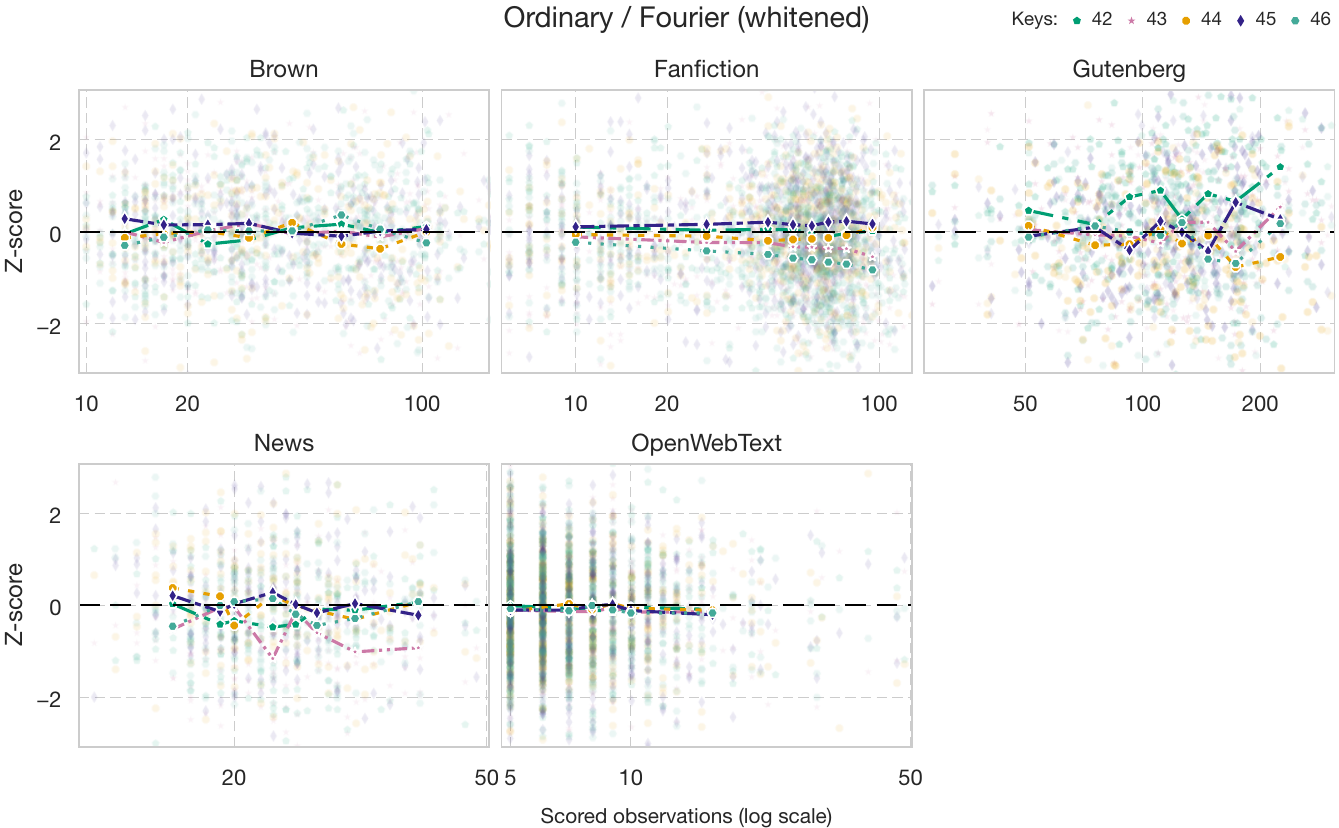}
\captionof{figure}{Learning a centering and whitening transformation for the sentence embeddings on a holdout dataset (here: the Brown dataset) corrects for much of the ordinary Fourier bias. However, this comes at the cost of statistical power, and the holdout set introduces a new empirical variable.}\label{z-distribution-ordinary-fourier}

\vspace{2em}

\includegraphics[width=\textwidth]{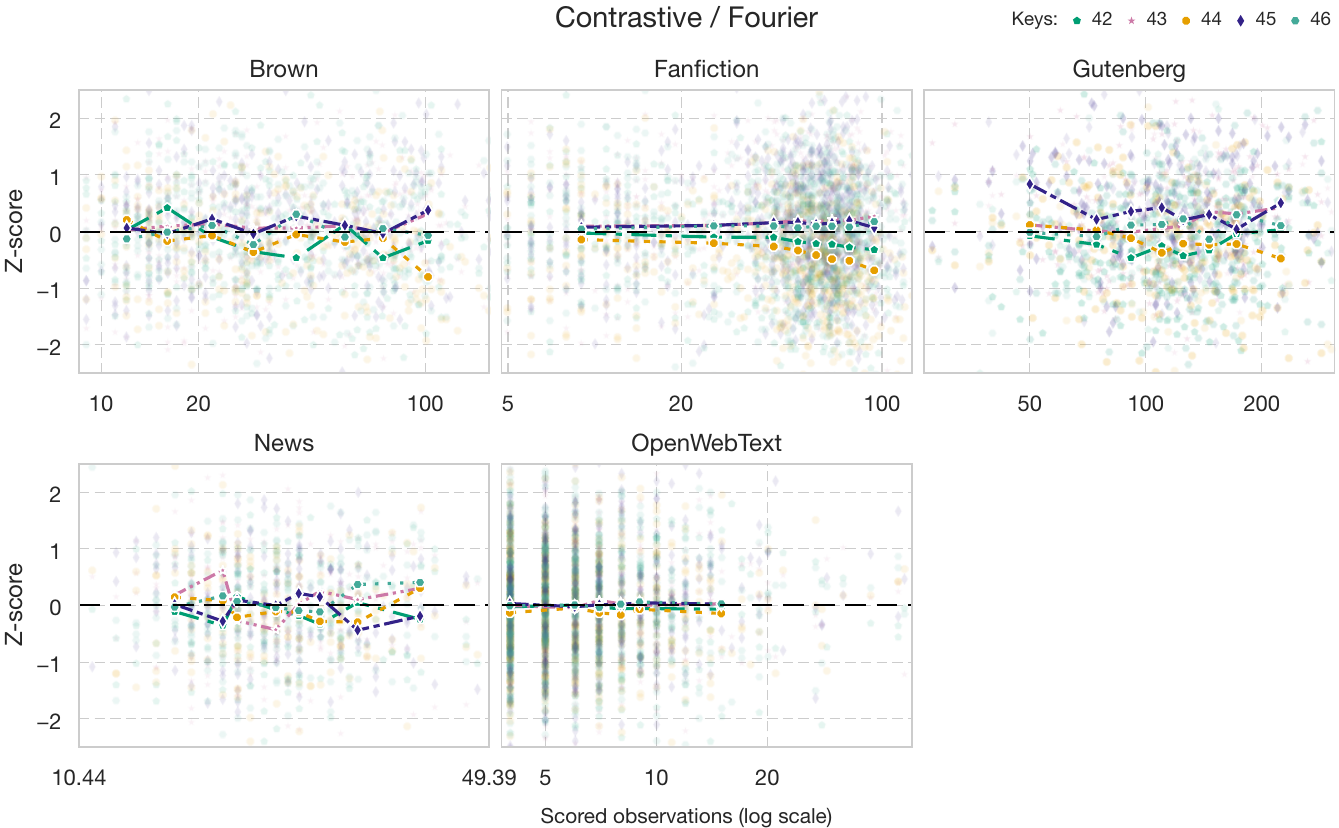}
\captionof{figure}{Distribution of $Z$-scores for contrastive scoring with Fourier seeding on all five datasets. Contrastive scores are much better calibrated than plain ordinary scores.}

}]

\end{document}